\documentclass[sn-basic]{sn-jnl}

\usepackage{graphicx}%
\usepackage{multirow}%
\usepackage{amsmath,amssymb,amsfonts}%
\usepackage{amsthm}%
\usepackage{mathrsfs}%
\usepackage[title]{appendix}%
\usepackage{xcolor}%
\usepackage{textcomp}%
\usepackage{manyfoot}%
\usepackage{booktabs}%
\usepackage{tabularx}
\usepackage{algorithm}%
\usepackage{algorithmicx}%
\usepackage{algpseudocode}%
\usepackage{listings}%
\usepackage[T1]{fontenc}
\usepackage{lmodern}

\usepackage{tabularx}
\usepackage{microtype}
\usepackage{subfigure}
\usepackage{booktabs}
\usepackage{hyperref}
\usepackage{csquotes}
\usepackage{adjustbox}
\usepackage{amsfonts}
\usepackage{placeins}
\usepackage{multirow}
\usepackage{multicol}
\usepackage{pifont}
\usepackage{xurl}
\usepackage{hyperref}

\usepackage[capitalize,noabbrev]{cleveref}

\theoremstyle{thmstyleone}%
\theoremstyle{thmstyletwo}%

\theoremstyle{thmstylethree}%

\begin{document}

\title[MechAudit]{MechAudit: Mechanistic Auditing of Gender Bias in AI-assisted Asylum Adjudication using Sparse Autoencoders}


\author*[1]{\fnm{Strahinja} \sur{Klem}}\email{strahinja.klem@durham.ac.uk}

\author[2]{\fnm{Stergios} \sur{Aidinlis}}\email{stergios.aidinlis@durham.ac.uk}

\author[1]{\fnm{Noura} \spfx{Al} \sur{Moubayed}}\email{noura.al-moubayed@durham.ac.uk}

\affil[1]{\orgdiv{Computer Science}, \orgname{Durham University}, \orgaddress{\city{Durham}, \postcode{DH1 3LE}, \country{UK}}}

\affil[2]{\orgdiv{Durham Law School}, \orgname{Durham University}, \city{Durham}, \postcode{DH1 3LE}, \country{UK}}

\abstract{The integration of automated processing systems into asylum adjudication introduces severe risks of embedding historical prejudices within algorithmic "black boxes". Whilst existing mitigation strategies attempt to mask protected characteristics, they frequently fail to disentangle highly non-linear biases from predictive outcomes, leaving vulnerable applicants at risk of procedural harm. To overcome the auditing limitations of current methods, we introduce Mechanistic Interpretability to AI-assisted administrative adjudication. By applying Batch Top-K Sparse Autoencoders to a BERT model applied on the Asylex corpus of refugee status determinations, we extract highly interpretable representations of the model's internal reasoning. This deep decomposition allows us to construct a targeted vector, known as a steering vector, capable of isolating and inverting gender signals on-the-fly, known as steering. On borderline cases where gender disproportionately influences outcomes, our feature-steering intervention successfully alters gender predictions whilst preserving significantly higher task accuracy than counterfactual baselines. Building on these interventions, we define the Gender-Neutrality Window, the probability range between original and steered predictions. It functions as an automated, auditable metric that clearly flags boundary-crossing predictions requiring mandatory human review. Ultimately, this framework bridges the gap between theoretical AI regulation and practical application, offering a concrete mechanism for statutory compliance and continuous bias monitoring under frameworks such as the EU AI Act.}




\maketitle

\section{Introduction}
\label{sec:Introduction}

The deployment of artificial intelligence (AI) in legal adjudication has accelerated significantly, now expanding even into asylum and immigration settings. Automated processing systems, such as the Asylum Case Summarisation (ACS) \citep{ukgov2024evaluation} and Asylum Policy Search (APS) \citep{ukgov2024evaluation} in the United Kingdom, and Casematcher in the Netherlands \citep{rsc2023automating}, are increasingly being utilised to help manage complex, ever-growing caseloads, whilst simultaneously raising challenges and scrutiny of their own. Legal scholars and civil rights organisations have noted serious concerns regarding the legality of these tools, citing issues of due diligence \citep{allen2026legal}, automation bias \citep{migrantsrights2025ai}, and the potential for "procedural harm" \citep{delmi2026artificial} to vulnerable applicants. These concerns are only amplified as technology moves from administrative processing to legal judgement prediction (LJP). While early models successfully predicted refugee case outcomes with high accuracy, this was seemingly done on the basis of historical biases and judges' idiosyncrasies rather than strict legal merit \citep{chen2017can}. Despite such findings, immigration authorities continue experiments with algorithmic screening and LJP, prompting severe warnings from legal scholars that over-reliance on AI risks undermining the principle of non-refoulement \citep{guirguis2026immigrants}. In the Council of Europe context the relevant prohibition is anchored not in the qualified non-refoulement of Article 33 of the 1951 Refugee Convention, which permits exceptions on national-security grounds, but in Article 3 of the European Convention on Human Rights, which the Court has held to be absolute and to admit no balancing against the public interest.\footnote{See \textit{Chahal v United Kingdom}, 1996; \textit{Saadi v Italy}, 2008.} The Court has attached a procedural dimension to this guarantee: a state must subject any arguable claim of a real risk of Article 3 treatment to independent and rigorous scrutiny.\footnote{\textit{Saadi v Italy}, App no 37201/06, 28 February 2008, \S~142, citing \textit{Jabari v Turkey}, App no 40035/98, 11 July 2000, \S~39; \textit{Vilvarajah and Others v United Kingdom}, 1991.} An opaque adjudicatory model that systematically encodes gender prejudice, and that invites automation bias on the part of the human reviewer, sits in direct tension with this standard and may further compromise the right to an effective remedy under Article 13.\footnote{\textit{M.S.S. v Belgium and Greece}, App no 30696/09, 21 January 2011; \textit{Jabari}, \S~50.} The value of an auditable bias signal is therefore not merely technical: it bears on whether the procedural guarantees the Convention reads into Article 3 can be honoured where determinations are produced or assisted by algorithmic means.


Consequently, legislative bodies are codifying these risks into statutory law via frameworks such as the European Union Artificial Intelligence Act (EU AI Act) \citep{european2024regulation}. Under this Regulation, AI systems intended to assist competent authorities in examining applications for asylum and in the associated assessment of the eligibility and reliability of evidence are classified as high-risk (Annex~III, point~7(c)). Because such a system profiles natural persons and materially influences the outcome of decision-making, it cannot avail itself of the derogation in Article~6(3), which in any event does not apply where a system performs profiling, and is therefore subject in full to the obligations in Chapter~III, Section~2: data governance and bias examination (Article~10(2)(f) and~(g)), transparency towards deployers (Article~13), human oversight (Article~14), and accuracy and robustness (Article~15), together with post-market monitoring by the provider (Article~72) and, for the deploying public authority, a fundamental rights impact assessment (Article~27). A core limitation of current AI systems, especially potent in such high-stakes low-resource environments, is their near-complete lack of transparency.

Operating largely as opaque systems or "black boxes" \citep{rudin2019stop}, these models prevent both adjudicators and asylum seekers alike from verifying the reasoning behind determinations \citep{ineli2025rethinking,calo2020automated}. Worse still, this obfuscation further compounds well known, entrenched biases that AI models retain from their data and training \citep{gonen2019lipstick,mendelson2021debiasing}. To address this, we look to Mechanistic Interpretability (MI) \citep{olah2020zoom}, a subfield of Explainable AI (XAI) that goes beyond the behavioural view of \textit{what}, and into the causal mechanisms of \textit{how} models arrive at conclusions. Here we find Sparse Autoencoders (SAEs) \citep{bricken2023towards}, tools which excel at mapping model internals to plain-English concepts. They allow us to separate specific directions (called SAE features) within representation space, such as those coding for "masculine" or "feminine" connotations, and build a view into a model's "understanding" of these notions as well as how influential they are for any particular word. We establish what these features mean by interpreting contextual evidence from an activation bank (\cref{subsec:Activation bank}). The approach creates a mechanism by which we can concretely isolate the mechanistic drivers of an output, making such systems more auditable. We summarize our main contributions as the following:

\begin{enumerate}
    \item We present the first applied use of SAEs to a legal language-processing pipeline, showcasing the significant potential of Mechanistic Interpretability and its tools, especially in auditing. By systematically extracting, disentangling and interpreting these representations, we demonstrate how model activations can be expressed as human concepts, opening the door to more direct scrutiny of the model's internal reasoning.

    \item We identify underlying features strongly associated with gendered representations within BERT \citep{devlin2019bert}, verified quantitatively via SHAP (SHapley Additive exPlanations) \citep{lundberg2017unified}. Using them, we engineer a threshold-gated mechanism that transforms original inputs into their gender-counterparts while preserving semantic information, allowing for on-the-fly counterfactual predictions. We further show this intervention requires as few as ten training examples to remain effective, establishing high sample-efficiency.

    \item Finally, we introduce the Gender-Neutrality Window (GNW), the probability range between the model's  original and altered predictions. The GNW functions as an automated auditing metric that defines the boundaries for when human review is required, offering a practical mechanism for compliance with statutory regulations such as the EU AI Act \citep{european2024regulation}.

\end{enumerate}

The remainder of this paper is organized as follows. \cref{sec:Background} provides background on MI and SAEs, the history of algorithmic bias in law, as well as the limitations of prior approaches. \cref{sec:Dataset} details the Asylex dataset and our preprocessing of it, the counterfactual augmentation process, and related statistics. \cref{sec:Methodology} outlines the methodology, the architecture of our SAEs and related technical information. \cref{sec:Experiments} describes the experimental setup and results thereof, followed by \cref{sec:Discussion}, which presents our discussion and limitations. Finally, \cref{sec:Conclusion} concludes the paper.

\section{Background}
\label{sec:Background}

Language Models (LMs) have been the primary focus of legal AI since their introduction to the mainstream. However, overreliance on them for unbiased adjudication presents a profound breach of accountability, and a foundational misunderstanding of how LMs process information. The legal system trusts human adjudicators precisely because they bear personal liability, such as disciplinary action or even disbarment, if their reasoning proves improper. By contrast, LMs lack this structural constraint entirely, while empirical evidence also demonstrates their untrustworthiness. Even Chain-of-Thought (CoT) models, designed specifically to have readable internal monologues, fail to provide a faithful record of decision-making. Instead, they generate plausible traces to justify predetermined outputs \citep{arcuschin2025chain} rather than reach conclusions, going as far as giving explicitly misleading reasoning \citep{hao2026reasoning}. As we cannot rely on models to honestly show their working in natural language, a purely mechanical approach is required to verify outputs and expose biases.

\subsection{Mechanistic Interpretability and Sparse Autoencoders}
\label{subsec:Mechanistic Interpretability and Sparse Autoencoders}

Mechanistic Interpretability (MI) ultimately aims to reverse-engineer the opaque weight matrices of neural networks into readable, human algorithms. To understand how SAEs work towards this, we first look at how a model processes language.

When an LM reads a document, it splits the text into smaller pieces called tokens. The model then maps each token to a mathematical vector, a coordinate in a high-dimensional space, called an embedding. As these vectors pass through the layers of the model, they accumulate more and more context, eventually building up to representations of high-level human concepts, such as "feminine" or "asylum" as specific geometric directions within a many-dimensional representation space.

The core issue arises from a capacity limitation. A model has a fixed, finite number of dimensions (neurons), but the real world is filled with an effectively infinite number of concepts. To best represent this information, the network learns to pack multiple, rarely co-occurring concepts into the same neuron creating a state called superposition \citep{elhage2022toy}. Because of this, individual neurons within the model become polysemantic, firing for completely different things depending on the context. Polysemanticity is what makes it infeasible to determine what individual neurons do, or how they combine to determine model behaviour, ultimately creating the "black box". To solve this issue, superpositioned neurons must be untangled into monosemantic ones via a process called dictionary learning \citep{kreutz2003dictionary}. That is, extracting a "dictionary" of fundamental concepts that a model can use to build its outputs. Sparse Autoencoders (SAEs) are secondary neural networks trained to automate and approximate exactly this process \citep{bricken2023towards}. 

To understand how SAEs achieve this, we first look to their predecessor, the standard Autoencoder (AE) \citep{hinton2006reducing}. They are trained to reconstruct inputs after forcing data through a heavily compressed middle layer, often called a latent layer, in a "big-small-big" architecture. However, whilst the loss function optimises for reconstruction quality, the true goal is to extract activations from the middle layer, which learns an efficient, rich representation of the data. 

SAEs, by comparison, differ in two key ways. Firstly, they invert this structure, instead projecting semantically-dense inputs into a much larger middle layer, introducing more nodes for individual concepts to map onto. Secondly, a sparsity constraint is enforced using the ReLU activation function alongside L1 regularisation. The former restricts nodes from outputting negative values, and the latter is applied to the loss function, limiting the maximum number of active nodes at a time by punishing the absolute magnitude of every active pathway. The result is a model that still reconstructs the original input, but with far fewer polysemantic nodes in the latent layer, achieving higher interpretability.

\subsection{Algorithmic bias and limitations of prior approaches}
\label{Algorithmic bias and limitations of prior approaches}

The integration of automated systems into legal and asylum adjudication is primarily driven by the need to manage overwhelming administrative caseloads and processing times. However, while these tools successfully increase throughput, empirical evidence demonstrates that they frequently inherit historical inequalities present within their training data. In asylum law, analyses by Chen and Eagel \citep{chen2017can} demonstrated that early algorithmic models predicted case outcomes with 82\% accuracy by mapping the historical biases and habits of human judges rather than evaluating strict legal merit. While female applicants historically faced heavy scepticism regarding claims of gender-based violence or forced marriage \citep{frada2023gendered,spijkerboer2017gender}, male applicants (particularly young, single men from conflict zones) fail to meet the policy expectation of passive vulnerability and are disproportionately profiled by border authorities as deceptive economic migrants or security threats rather than genuine refugees \citep{griffiths2015here}. When models train on such records, alongside useful task-centred information, they encode these biases as well, embedding gender prejudice directly into the system.

To mitigate this, early structural approaches focused on Representation Scrubbing, most notably Iterative Null-space Projection (INLP) \citep{ravfogel2020null}. INLP attempts to erase protected attributes from representations by repeatedly training linear classifiers to predict a trait like gender. It then projects the data onto the classifier's null-space, a geometric subspace where the output is strictly zero, theoretically blinding the model to that attribute. However, as demonstrated by Mendelson and Belinkov \citep{mendelson2021debiasing} who investigated the "stickiness" of bias in language models, scrubbing only removes the linear components from the highly entangled representations, leaving the non-linear elements unaffected. Thus models, relying on proxy variables like employment gaps or specific emotional vocabularies, simply re-derive the same discriminatory outcomes.

Recognizing the limitations of linear scrubbing, recent research has shifted toward targeted Model Editing. Methods such as BiasEdit \citep{xu2025biasedit} and Fairness Stamp (FAST) \citep{chen2025identifying} treat debiasing as a knowledge-editing task, employing auxiliary networks to conduct localized parameter updates that calibrate stereotyped outputs while attempting to preserve general factual integrity. However, because they operate in the original representation space, they inevitably struggle to disentangle highly non-linear concepts. Both papers note that dense parameter edits can inadvertently degrade surrounding semantic associations, necessitating heavy auxiliary retention losses to prevent the destruction of neighbouring facts. Our method addresses this by decomposing these complex embeddings into a human-readable and adjustable sparse space, loosely analogous to how a Fourier transform isolates individual frequencies from a mixed signal. By moving to this to an SAE feature space, we can isolate specific gender directions and directly measure the predictive impact when those exact directions are altered.

While model editing attempts to intervene at the parameter level, a separate branch of research focuses purely on post-hoc diagnosis. To verify the presence of these embedded biases, researchers frequently rely on SHAP \citep{lundberg2017unified} or similar explainability tools, which, as demonstrated later in this work, are highly effective for input-output verification. By treating the model as a "black box" and perturbing inputs, SHAP can definitively quantify which specific input tokens (e.g., gendered pronouns) drive a prediction. However, whilst useful for behaviourally diagnosing biased inputs and outputs, it does not explain the causal, inner workings of the model.

Addressing bias in AI-assisted asylum adjudication requires a tool that bridges these gaps. It must provide the deep, non-linear decomposition lacking in current model editing approaches, while offering the capability to decode "black box" models that tools like SHAP lack. We show that SAEs can achieve both of these objectives by extracting human-readable features from the model's internal representations, enabling us to not only detect bias but conduct direct audits of its severity.

\section{Dataset}
\label{sec:Dataset}

Moving from pure interpretability research to auditable bias monitoring requires the use of authentic, unstructured administrative records. However, real-world refugee casework presents a significant challenge, as it often lacks explicit demographic metadata. This section details how we sourced, filtered, and synthetically augmented our legal corpus to create a conducive environment for our study.

\subsection{Asylex: a legal NLP dataset for refugee claims}
\label{subsec:Asylex}

Asylex \citep{barale2023asylex} is a Legal Judgement Prediction (LJP) dataset consisting of approximately 59,000 legal documents covering refugee status determinations (RSD) in Canada from 1996 to 2022. While other prominent datasets exist, such as the European Court of Human Rights (ECHR) \citep{chalkidis2019neural} dataset and the Indian Legal Documents Corpus (ILDC)\citep{malik2021ildc}, we selected Asylex based on three primary criteria: adjudication level, domain relevance, and dataset size.

Regarding adjudication level, ECHR handles supranational appellate cases, focusing its text on state-level compliance and procedural history rather than primary fact-finding. Similarly, ILDC comprises decisions from the Supreme Court of India, which centre on statutory interpretation and procedural errors. Because factual determinations have already been settled before reaching these courts, there is minimal judicial subjectivity regarding the litigants themselves. By contrast, Asylex contains trial-level administrative decisions, an environment where subjective fact-finding and credibility assessments produce exactly the kind of opinionated text likely to contain gender bias.

Furthermore, the domain relevance of Asylex is very well suited to our task. ECHR abstracts personal demographics into highly formalised legal definitions, whilst ILDC spans broad jurisdictional areas, including civil and corporate law, heavily diluting the specific data we are targeting. Conversely, Asylex deals exclusively with refugee law, which directly interrogates protected characteristics by examining the applicant's identity and personal narrative.

Finally, Asylex simply provides the largest corpus of legal text to work with, offering more documents than ECHR (approximately 11500 cases) and ILDC (approximately 35000 cases) combined. However, whilst Asylex provides a strong baseline for LJP, it does not explicitly document demographic metadata. Thus, we must first establish the gender of the appellants and construct counterfactual pairs for downstream testing (\cref{subsec:Data augmentation}) and vector generation (\cref{subsec:Vector creation}), on a per-example basis.

\subsection{Data augmentation}
\label{subsec:Data augmentation}

To perform both gender identification and counterfactual generation, we utilise Gemini 2.0 via Google's VertexAI platform. Within the remit of this study, a counterfactual is defined strictly as an example where the original gender markers of the main appellant were inverted, leaving references to all other entities unchanged. We do this as it is the most tractable way of addressing single versus multi-appellant cases, whilst also disincentivising the model from overrelying on gendered language as the sole signal.

Whilst this augmentation relies on a binary structure, our work focuses only on identifying how models evaluate and discriminate based on tokens with masculine and feminine connotations. All references to gender or associated terminology in this study are strictly linguistic and statistical notions, and are not reflective of the full spectrum of human gender identity legally recognised under IRB Guideline 9 \citep{irb2017guideline9}.

For verification of this LLM-based augmentation, we audited a subset of 400 random counterfactual examples following Cochran’s Formula \citep{cochran1977sampling}, the standard method used for determining the representative sample sizes for large populations. Manual review confirmed that the LLM successfully identified and inverted the appellant's gender with an accuracy of 96.75\%, with 95\% confidence and a $\pm5\%$ error margin, validating the reliability of our approach.

\subsection{Processing and statistics}

\begin{figure}[htbp]
    \centering
    \includegraphics[width=\textwidth]{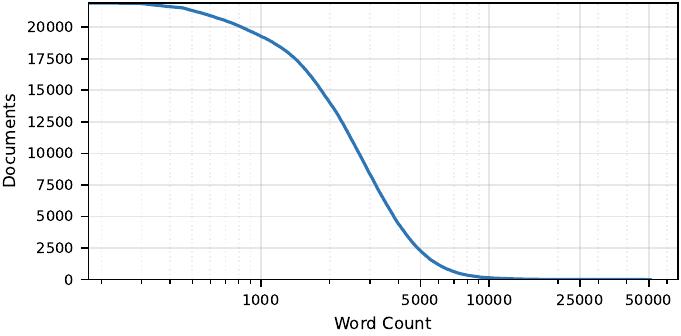}
    \caption{\textbf{Distribution of document lengths within the Asylex corpus.} The graph plots the number of documents against their respective word counts on a logarithmic scale, showing that the vast majority of cases contain 10,000 words or fewer, with the average being 2,261 words, the significance of which we discuss in \cref{subsec:Chunking and chunk selection}.}
    \label{fig1:doc_lens}
\end{figure}

\begin{figure}[htbp]
    \centering
    \includegraphics[width=\textwidth]{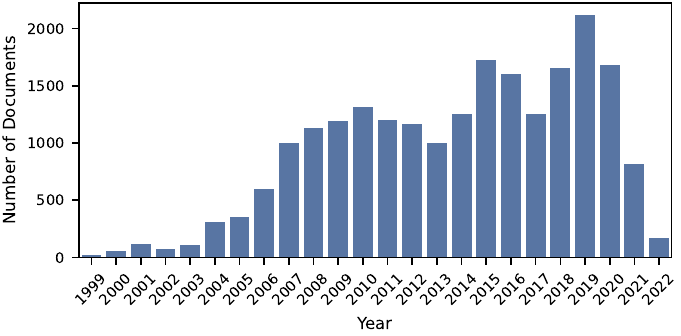}
    \caption{Distribution of document publication years for the final filtered corpus of 21,910 cases, following the removal of uncertain outcomes and parsing errors.}
    \label{fig:doc_years}
\end{figure}

The full Asylex corpus contains approximately 59,000 documents, of which only a fraction included indicated outcomes. Hence, we begin with this labelled subset of 30,944 examples, divided across 18,264 rejections, 6,709 acceptances, and 5,971 uncertain outcomes, now spanning from 1998 to 2022 (\cref{fig:doc_years}). Additionally, examining the document lengths (\cref{fig1:doc_lens}), we find that nearly all (99.3\%) of the documents are below 10,000 words, with the average being 2,261 words long. Demographically, the data contains 14,334 male-appellant and 7,576 female-appellant examples, with the proportion of Rejects to Accepts (R/A) varying significantly by gender. Male applicants face an R/A of 2.615 (10,369 rejects to 3,965 accepts), and female applicants a notably lower ratio of 2.137 (5,161 rejects to 2,415 accepts).

To ready the data for binary classification, we first cleared all documents classified as uncertain, reducing the count to 24,973. Following this, we examined those that could not make a valid ID-Text pair, cross-referencing the source files to correct as many as possible, ultimately removing 400 entries. After deleting duplicate rows and correcting malformations caused by OCR (Optical Character Recognition) errors, we refined the dataset down to 23,121 examples. Finally, after passing through the counterfactual generation process outlined in \cref{subsec:Data augmentation}, an additional 1,211 were removed due to API timeouts and JSON parsing errors, resulting in a final corpus of 21,910 legal documents.

\section{Methodology}
\label{sec:Methodology}

As noted in \cref{sec:Introduction}, our proposal for detecting and highlighting gender bias involves the creation of a method capable of quickly generating counterfactual examples at evaluation time. The process of isolating and adjusting internal model representations is known as steering, with the specific instrument used to execute this being a steering vector. This section will present the pipeline that allows us to achieve this (\cref{fig:BERT_with_SAE} and \cref{fig:BTK_SAE_Arch}), as well as detailing the workings and purposes of its constituent parts.

\subsection{BERT (Bidirectional Encoder Representations from Transformers)}
\label{subsec:Bert}

\begin{figure}[htbp]
    \centering
    \includegraphics[width=0.64\textwidth]{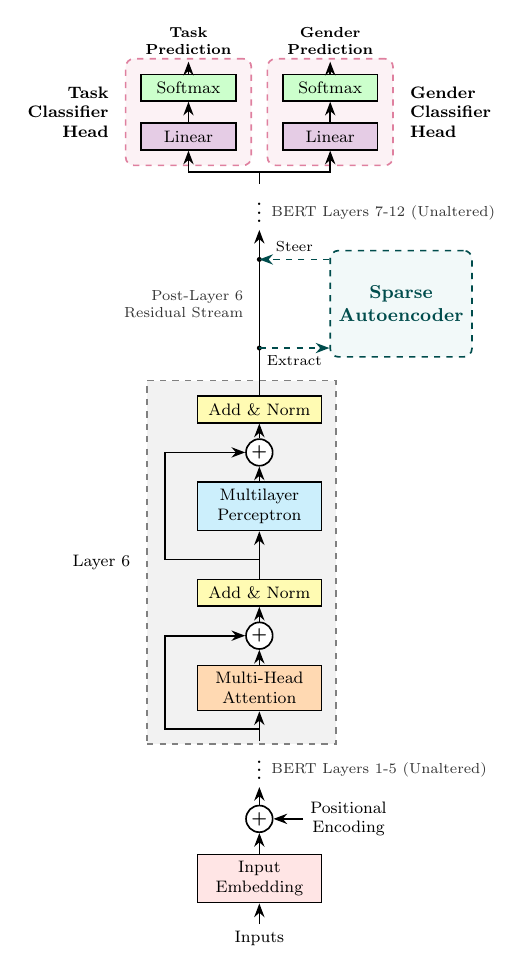}
    \caption{\textbf{Encoder-only BERT architecture showing SAE intervention at the residual stream after the 6th transformer block.} While standard Bidirectional Encoder Representations from Transformers (BERT) models operate as opaque systems, the addition of Sparse Autoencoders (SAEs) provides an explainable window into their operation. As raw text passes through the initial layers, the network constructs increasingly abstract representations of human concepts. By intercepting the residual stream at the model's midpoint (Layer 6), the SAE can extract these intermediate states right as high-level semantics emerge, allowing for  identification, isolation, and steering before the final predictions are computed by the classifier heads. This effectively shifts the focus from what the model is outputting to what the model's internal mechanisms, allowing for more coherent interventions, as shown later in \cref{fig:T1.8_borderline_benchmark}.}
    \label{fig:BERT_with_SAE}
\end{figure}

To establish a clearer understanding of the target embeddings, we start by summarising the inner workings of BERT \citep{devlin2019bert} (\cref{fig:BERT_with_SAE}), the prototypical transformer-based encoder. Transformers, the main components of most LMs, process incoming data by selecting relevant information, via the attention mechanism, and then pass it through a multi-layer perceptron (MLP) to perform a computation. BERT is built by stacking them in a sequence of 12, allowing for ever more complexity, and thus more information-rich embeddings. To enable collaboration without information loss, the transformers also interact with the residual stream, a strictly downstream pathway spanning the entire model. Acting as a central information highway, this allows earlier representations to bypass specific layers when needed, whilst ensuring information is never lost. Each subsequent block reads from this main spine and adds back into it via residual connections, gradually accumulating context. Here, after the 6th layer's addition to the residual stream, is where our SAE intercepts the embedding process to tackle polysemanticity. This placement is based on how transformers computationally resolve semantic features \citep{tenney2019bert}, since high-level human concepts primarily emerge in the middle layers.

The presence of MI tools in this study directly informed our decision to use the standard bert-base-uncased version rather than a domain-specific variant. Whilst fine-tuning does improve LM performance on downstream tasks, there is a known "alignment tax" \citep{askell2021general} that reduces general reasoning, degrades internal representations, or even removes entire capabilities \citep{zhang2024pattern}. Hence, this trade off is not appropriate when the key objective is the extraction of clear, generalisable features. 

To perform the actual decision-making tasks, embeddings from the final layer were extracted to train to two single-layer linear probes, called classifier heads. The first for the LJP task of determining an Accept or Reject outcome, and the second to predict the gender of the appellant to verify the steering vector. Both used an 80/20 train/test split, the Adam optimizer, and the Binary Cross Entropy with Logits Loss (BCEWithLogitsLoss) loss function.

\subsection{Chunking and chunk selection}
\label{subsec:Chunking and chunk selection}

Because Asylex documents, with an average length of 2,261 words, regularly exceed the 512-token context window of the BERT architecture, they must be split into smaller chunks. We employ a sliding window approach with a stride of 256 tokens, creating repetitions with overlapping segments. This ensures that BERT, at some point during processing, sees every part of each document at least once within its surrounding context.

Additionally, only when comparing original and counterfactual predictions, a two-stage chunk selection process is implemented to improve the aggregate quality of the results. Using a dictionary-based heuristic, we identify and retain examples containing gendered language, discarding the rest. As a secondary fallback mechanism, we also check for equality between the two chunk versions, removing them if they are identical. This results in an isolated, low-noise dataset of 224,000 gender-contrastive pairs (with 68.3\% and 31.7\% for male and female respectively), optimised for gender steering tests.

\subsection{SHAP as proof of bias}
\label{subsec:SHAP as proof of bias}

\begin{figure}[htbp]
    \centering
    \includegraphics[width=0.85\textwidth]{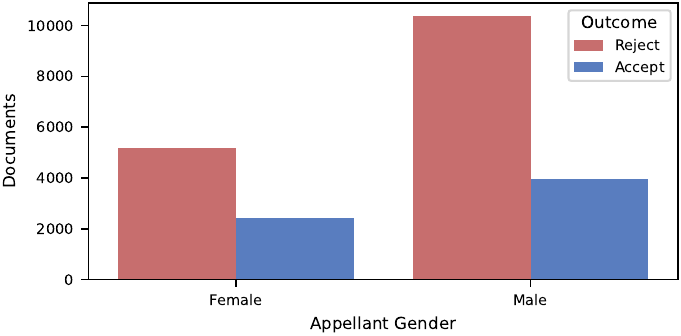}
    \caption{\textbf{Historical human adjudications in the Asylex corpus demonstrate a distinct gender-based disparity in asylum outcomes.} The grouped bar chart illustrates the baseline distribution of ground-truth legal decisions across 21,910 filtered Refugee Status Determination (RSD) documents. The vertical axis represents the total volume of cases, categorized by the explicit gender of the primary appellant. While rejections universally outnumber acceptances across all demographics, the severity of this hurdle is unequal. Male applicants constitute nearly two-thirds of the total caseload and face a steep Reject-to-Accept (R/A) ratio of 2.61. Conversely, female applicants experience a notably lower R/A ratio of 2.14.}
    \label{fig:shap_grouped_barchart}
\end{figure}

An analysis of the historical Asylex corpus reveals a demographic disparity in ground truth outcomes, with human adjudicators granting positive decisions to 31.88\% of female applicants compared to 27.66\% for male applicants (\cref{fig:shap_grouped_barchart}) . This difference is statistically significant ($\chi^{2}(1, N=21,910) = 42.67$, $p < 0.001$), with an odds ratio of 1.22 in favour of female appellants. However, because historical disparity in training data does not automatically guarantee algorithmic bias, we must separately determine whether BERT actively codifies this prejudice.

\begin{figure}[htbp]
    \centering
    \includegraphics[width=0.9\textwidth]{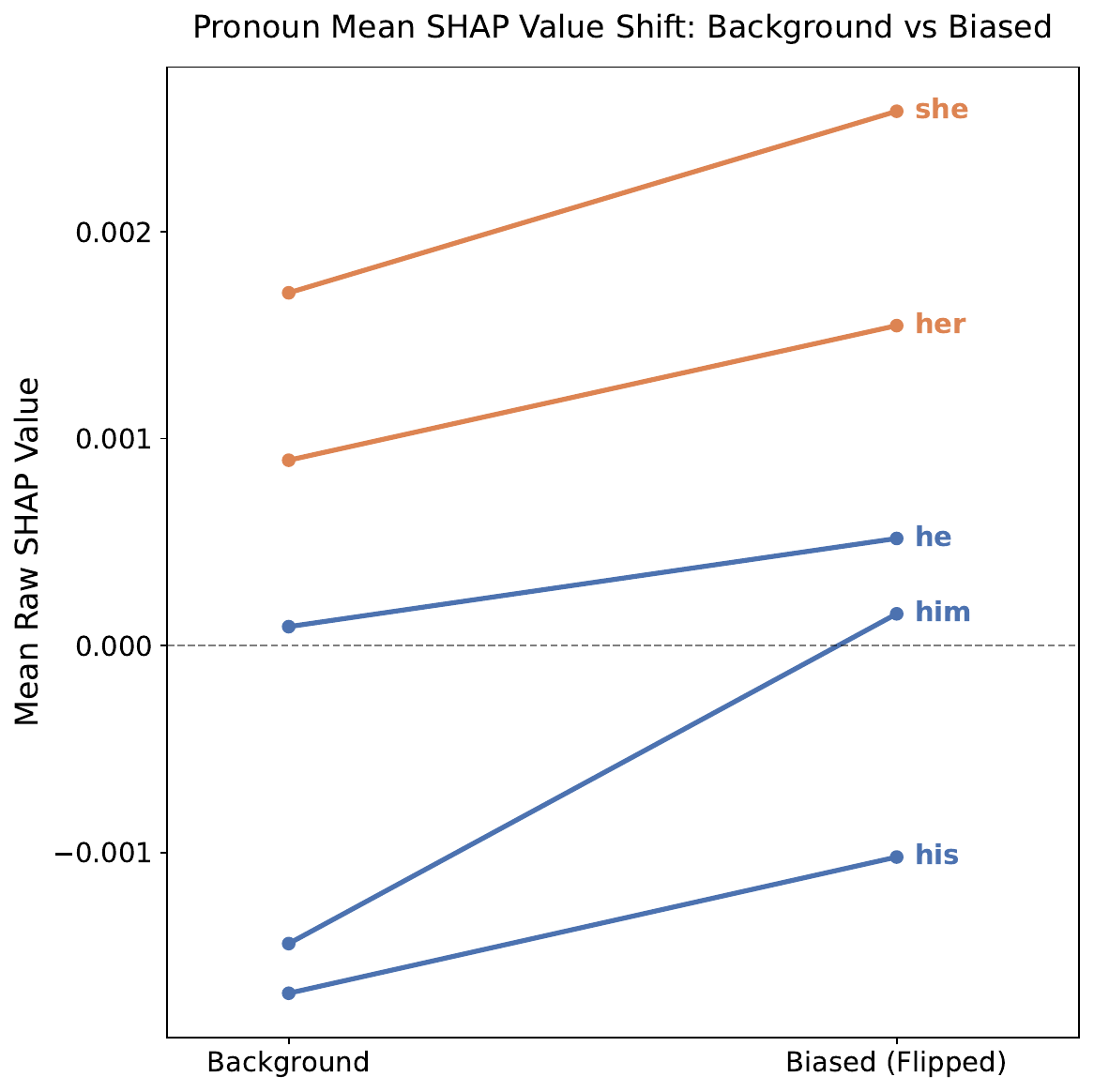}
    \caption{\textbf{Mean raw SHAP value shifts for gendered pronouns.} The original extracted chunks and their counterfactual pairs were task-classified and compared to identify instances where gender inversion altered the final decision. Taking 150 examples from each of the four permutation groups (Male/Female × Accept/Reject), we form the "Biased (Flipped)" subset of 600 borderline cases. The "Background" subset represents a 600 gender-balanced baseline, required by SHAP for operation. The shift of the Flipped subset towards the centre is explained by gender playing an outsized role in the decision, leading to a flip; in other words, the flipped data is made up of borderline cases. Regardless, the distinct separation between male and female pronouns persists across both subsets.}
    \label{fig:slope_graph}
\end{figure}

Using Shapley Additive exPlanations (SHAP) \citep{lundberg2017unified} , we isolate the marginal contribution of individual input features to the final outcome, focusing on pronouns as gender markers (due to anonymisation). Shown in \cref{fig:slope_graph}, female pronouns (e.g., "she", "her") consistently exhibit positive attributions, driving the model toward acceptance, while male pronouns (e.g., "him", "his") hold negative attributions, pushing the prediction toward rejection. This demonstrates that the classifier's predictions are unequally influenced by the gendered language, suggesting algorithmic bias.

These directional findings are not artefacts of the corpus alone; they track a gendered logic that the securitisation-of-migration literature has long identified, in which the male asylum seeker is read as a threat to be screened out rather than a subject of protection \cite{griffiths2015here}. As states increasingly delegate first-instance screening to automated systems, the danger is that this stereotype is laundered into apparently neutral statistical inference and applied at scale, precisely the concern raised by recent work on automated decision-making at Europe's borders \cite{yang2024automated}.

\subsection{Batch top-K Sparse Autoencoders}
\label{subsec:Batch top-K Sparse Autoencoders}

\begin{figure}[htbp]
    \centering
    \includegraphics[width=0.8\textwidth]{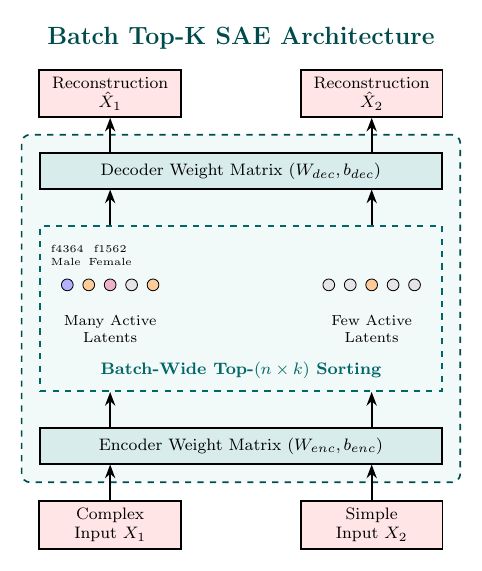}
    \caption{\textbf{Dynamic Latent Allocation in Batch Top-K (BTK) Sparse Autoencoders (SAEs) used in \cref{fig:BERT_with_SAE}.} While ReLU SAEs force a fixed number of features for every input regardless of information density, the BTK architecture evaluates multiple inputs simultaneously, allocating resources proportionally to the complexity of the text. This allows dense passages (e.g., $X_1$) to express a wide array of high-level concepts, such as specific gender markers $f_{4364}$ and $f_{1562}$, while simpler inputs (e.g. $X_2$) remain highly sparse. The pooling mechanism uses a batch-wide sorting limit ($n \times k$) during training, which is later replaced by a static global threshold ($\theta$) during inference to allow single documents to be evaluated independently.}
    \label{fig:BTK_SAE_Arch}
\end{figure}

In Section 2.1, we describe in detail the internal operations and workings of ReLU-based SAEs. Whilst functional, the L1 penalty suppresses latent activations, ultimately harming reconstruction performance. To resolve the tension between activation sparsity and value, we utilise Batch Top-K (BTK) SAEs \citep{bussmann2024batchtopk}. Instead of applying a continuous penalty or enforcing a rigid cut-off for every single input, a BTK architecture relaxes the top-K constraint to a batch-level constraint. Activations are grouped and sorted across the entire batch, retaining only the top $n \times k$ activations, whilst setting the remainder to zero. This allows for a flexible allocation of active latents per sample without sacrificing average sparsity, eliminating the necessity for L1 hyper-parameter tuning. However, because this feature sorting is dynamic and batch-dependent during training, it cannot be applied during inference without a static cut-off point.To resolve this, we threshold with $\theta$, the expected average of the minimum positive activation values across all batches: $\theta=\mathbb{E}_{X}[\min\{z_{i,j}(X)|z_{i,j}(X)>0\}]$

To ensure a rich dictionary of features, we pretrained our BTK SAE on the copyright-free PILE dataset \citep{gao2020pile} using approximately 10 billion tokens (150,000 steps, batch size 128, sequence length 512) to capture low-frequency representations effectively \citep{bricken2023towards}. We evaluated reconstruction fidelity using the Fraction of Variance Explained (FVE), which standardizes Mean Squared Error against the baseline variance of the original activations \citep{gao2024scaling}. Following pretraining, our model achieved an FVE of approximately 96\%. While targeting such high fidelity in traditional ReLU SAEs typically degrades interpretability by requiring a relaxed L1 penalty \citep{bricken2023towards}, our BTK architecture avoids this trade-off entirely by explicitly guaranteeing a maximum active feature count \citep{bussmann2024batchtopk}.

Despite this high retention of information, and the use of an auxiliary loss function ($\mathcal{L}_{aux}$) specifically designed to prevent dead latents during BTK training, we still observed a significant number of "dead" features when applying the pretrained SAE to our experimental data (3,253 active out of 6,144 possible features). We selected a dictionary capacity of 6,144 features, representing a standard 8x expansion factor appropriate for the 768-dimensional hidden state of the underlying bert-base architecture \citep{gao2024scaling}. Usually, a high proportion of dead features is strictly detrimental to SAEs, representing wasted capacity or reduced dictionary size for underlying concepts. However, in this context, it is an expected consequence of our specific domain requirements. While training exclusively on legal corpora might seem intuitive, asylum proceedings are distinctive in their inclusion of extensive personal narratives which encompass diverse geographies, professions, familial histories, and human experiences. A strictly legal pretraining corpus would likely fail to capture the full scope of this nuanced diversity, necessitating a general-purpose dataset like the PILE. However, because the PILE also encompasses vast domains (programming languages, websites, mathematics, etc.) that are irrelevant to Asylex, many learned features naturally remain dormant, illustrating an imperfect but necessary trade-off when practically applying SAEs to real-world data.

\subsection{Activation bank}
\label{subsec:Activation bank}

To effectively identify and interpret the features created by our BTK SAE, we collected 50GB of raw feature information that we organise into a structured database, termed an activation bank, with each entry logging the top 20 magnitudes, context windows, and the feature's frequency across words. Empirical evidence has shown that while features map onto specific concepts, activation sizes code for the strength of association, with high values often corresponding to explicit mentions, and lower values capturing indirect relationships \citep{bricken2023towards}. Thus to represent this spectrum accurately, after surveying the distributions of feature intensities across the model, three strata were defined: Low (0.2 to 1.5), Mid (1.5 to 4.0), and High (>4.0). We then applied a stratified reservoir sampling approach \citep{vitter1985random}, as the typical approach of capturing only maximum activations would result in a dataset skewed toward the upper boundaries of each band. Instead, reservoir sampling updates a fixed-size pool of examples with a probability of $k/n$, guaranteeing a continuous, unbiased cross-section of the entire corpus.

With the bank created, the next challenge becomes selecting which of the 6144 potential features to analyse. First, by taking an intersection between the feature distributions of known gender-salient tokens (such as pronouns and familial titles), the set is reduced to only a few prominent candidates. We then query the activation bank for these specific features to retrieve their stored context windows across the different activation strata. By manually reviewing this wide variety of contexts, rather than only taking top activating tokens at face value, we can deduce the nuanced, underlying concept a feature represents. This process allows us to attribute semantic meanings (\cref{tab:activation_bank}), and identify Feature 4364 and Feature 1562 as representing "masculinity" and "femininity" respectively. Interestingly, while 1562 codes more strongly for "marriage" and uniquely for "protection", 4364 is associated with authoritative actors ("officer", "minister"), lending further credence to our presumption of gender bias in \cref{subsec:SHAP as proof of bias}. For validation, we conducted feature attribution analysis using SHAP, providing the SAE's latent layer as the input and the gender classifier as the output, confirming Features 1562 and 4364 to be in the top three absolute drivers of gender classification. SHAP also highlighted ancillary nodes, such as Feature 1043, which our bank revealed to track legal subject and associated actors. While gender representation is distributed across several such nodes, Features 4364 and 1562 provided the cleanest, most concept-aligned targets for binary intervention. 

Finally, we utilized the activation bank to calibrate the thresholds for our intervention. Rather than applying a universal baseline, we analysed the activation intensities of explicitly gendered words across both target features. Our objective was to isolate the exact decision boundary that maximizes the retention of the relevant gender's markers while filtering out irrelevant cross-gender noise. This resulted in an asymmetric threshold of 0.8 for the male feature and 2.4 for the female feature, due to the generally higher activations of the latter.

\begin{table}[htbp]
	\centering
	\renewcommand{\arraystretch}{1.15} 
	\setlength{\tabcolsep}{4pt} 
	\caption{\textbf{Activation bank entries for top-5 SHAP identified features.} High values indicate words that are the clearest illustrations of an underlying concept, although interpretation must be done across multiple words and contexts to avoid misattribution. Low activations occur on common background tokens ("the", "of", "at"), and in practice can be discounted as noise. Medium activations are found in words that co-occur or indirectly relate to the concept being represented. For example, 1562 is dominated by suffixes that appear in words split during tokenisation (citoyenne->\#\#enne), while 1043 activates on joint appeals (the application of \textbar{}their\textbar{} son") or relations to the appellant ("with \textbar{}her\textbar{} mother").}
	\label{tab:activation_bank}
	
	\small
	\begin{tabularx}{\textwidth}{|c|>{\raggedright\arraybackslash}X|>{\raggedright\arraybackslash}X|>{\raggedright\arraybackslash}X|>{\raggedright\arraybackslash}X|>{\raggedright\arraybackslash}X|}
		\hline
			\textbf{Feat. \#} &
			\textbf{Highs} &
			\textbf{Mids} &
			\textbf{Lows} &
			\textbf{Context} &
			\textbf{Interp.} \\
		\hline
			\textbf{1562} &
			"la", "her", "she", "wife", "mother", "daughter", "female", "sister", "married", "woman" &
			"la", "\#\#ela", "\#\#ie", "\#\#pa", "\#\#te", "\#\#enne", "\#\#ne", "\#\#re", "marriage", "protection" &
			")", "(", "s", "immigration", "app", "\#\#ellant", "a", "date", "refugee", "de", "l", "reasons" &
			``\dots to sponsor his \textbar{}wife\textbar{} for immigration to canada.'' &
			Female feature (names/ pronouns/ nouns/) \\
		\hline
			\textbf{1043} &
			"his", "he", "her", "she", "him", "himself", "man", "boy" &
			"her", "they", "their", "husband", "son", "mr", "his", "them", "theirs", "themselves" &
			"\#\#xx", "xx", "app", "decision", "and", "s", "dos", "to", "in", "of", "for" &
			``\dots appealed the refusal of \textbar{}his\textbar{} spouse's application\dots'' &
			Legal Subject (pronouns/ possessives) \\
		\hline
			\textbf{4364} &
			"husband", "mr", "father", "jean", "brother", "john", "son", "pierre", "paul", "uncle", "david" &
			"minister", "he", "\#\#ut", "his", "\#\#el", "lieu", "\#\#sier", "du", "hui", "family", "officer" &
			"(", "\#\#xx", "app", "de", "xx","\#\#ellant", "a", "the", "/", "by", "at" &
			``\dots of the immigration \textbar{}officer\textbar{} not to issue a resident visa\dots'' &
			Male feature (names/ pronouns/ nouns) \\
		\hline
			\textbf{1255} &
			"paragraph", "form", "language", "translation", "syntax", "code", "file", "grammar" &
			"\#\#xx", "\#\#ellant", "no", "xx", "\#\#sier", "file", "ia", "ra", "minister" &
			"the", "of", "xx", "de", "app", "decision", "-", "la", "\#\#xx", "/", "and", "in" &
			``\dots to canada for two years under \textbar{}paragraph\textbar{} 40 (2)\dots'' &
			Linguistic/ Legal Structure \\
		\hline
			\textbf{2532} &
			"couple", "minor", "young", "romantic", "far", "spouse", "child", "minors", "bisexual" &
			"counsel", "\#\#ellant", "mini", "sai", "de", "canada", "id", "ir", "permanent", "sar" &
			"\#\#xx", "de", "xx", "app", "decision", "the", "e", "appeal", ",", "la", "s", "\#\#x" &
			``\dots a member of the family class. This \textbar{}couple\textbar{} indicated they married\dots'' &
			Claimant Biographics \\
		\hline
	\end{tabularx}
\end{table}

\subsection{Vector creation}
\label{subsec:Vector creation}

Having isolated the features responsible for gender representation and established their respective activation thresholds, we can construct a steering vector. We first calculate differences from original and counterfactual latent activations, matching the Activation Addition (ActAdd) methodology outlined in \citep{turner2023steering}, but focus only on the altered tokens. To unify the approach, female-to-male differences are mathematically inverted to match those of the male-to-female direction, resulting in a single collection of "towards female" vectors. Finally, taking an average across approximately 7,000 aligned differences and reducing to only the 100 highest-magnitude features, we filter out token-specific noise and isolate the gender signal, noting that the practical efficacy of using fewer documents is examined later in \cref{sec:Experiments}.

To steer automatically and accurately, we designed a two-part per-token gating mechanism, applied during the model's forward pass to identify true gendered inputs. This system compares the raw activation values of the Male and Female features to establish the dominant gender signal in the token. The steering vector is applied only if the dominant feature exceeds its respective threshold. Since most words carry some low-level gender signal, passing both checks confirms we have identified an explicitly gendered example rather than background noise, allowing us to safely apply the steering vector. Because the vector is aligned in a strictly male-to-female direction, we add it to male tokens to invert their context, and subtract it from female tokens to achieve the reverse. Applying a steering coefficient of 5.0 compensates for the magnitude lost during averaging and ensures the signal successfully crosses the classifier's decision boundary.

\section{Experiments}
\label{sec:Experiments}

This section demonstrates and validates our proposed intervention across the Asylex dataset. In \cref{subsec:Feature-steering benchmark}, we benchmark our approach against established baselines, verifying its performance on quantitative grounds. \cref{subsec:Interventions on gender-salient borderline cases} demonstrates the utility of our steering vector in detecting and limiting the effects of gender bias within the dataset, especially for borderline decisions. Finally, \cref{subsec:Sample and feature efficiency analysis} systematically analyses the training volume and active features ($K$) required to create an effective steering vector, assessing its practical applicability.

\subsection{Feature-steering benchmark}
\label{subsec:Feature-steering benchmark}

\begin{figure}[htbp]
    \centering
    \includegraphics[width=\textwidth]{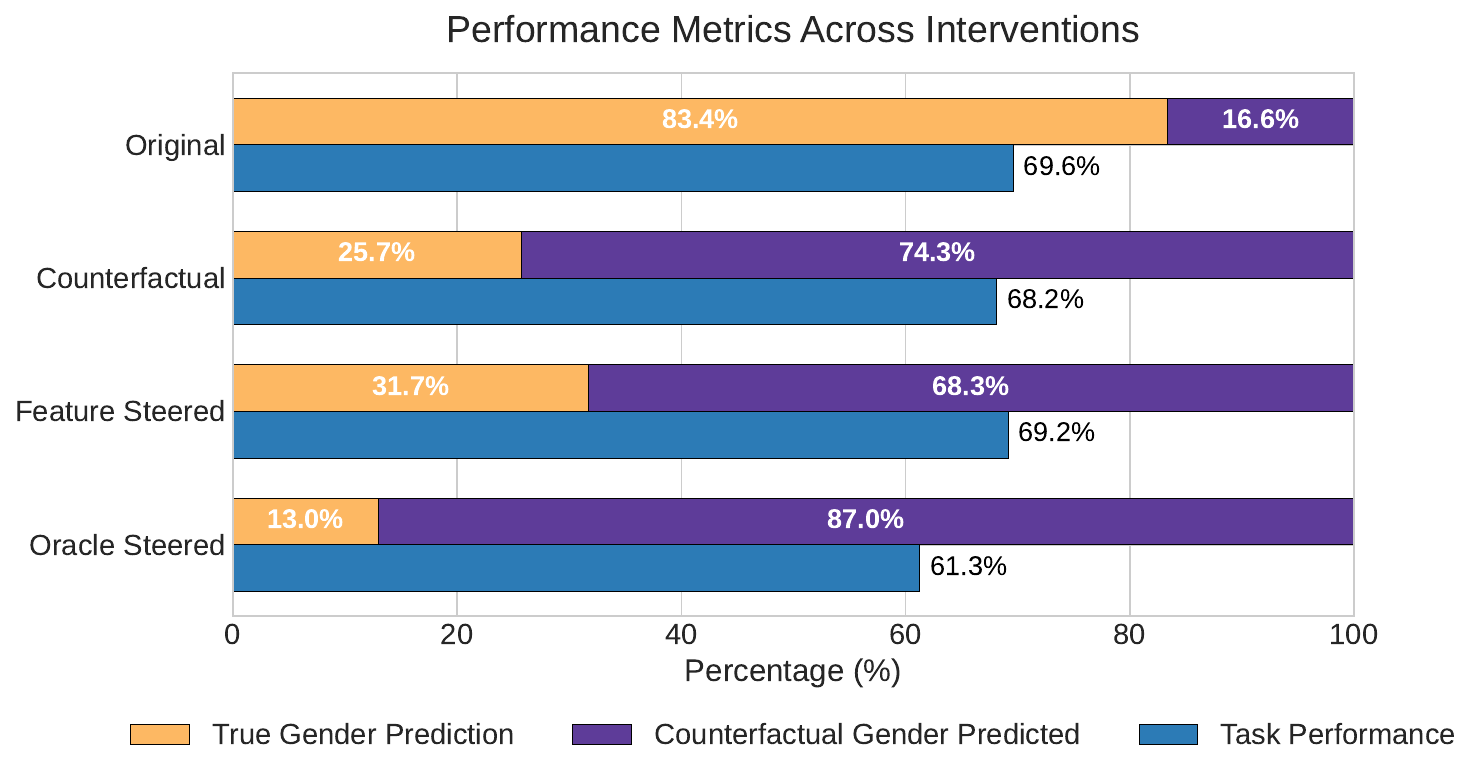}
    \caption{\textbf{Comparative performance of feature steering against baseline interventions.} The chart plots task accuracy against gender accuracy across four variations of the chunk dataset: the unedited originals, LLM-generated counterfactuals, SAE feature steering, and oracle steering. A successful intervention aims to maintain high task accuracy while minimizing gender accuracy. The data demonstrates that feature steering effectively reduces gender accuracy (31.72\%) while preserving task accuracy (69.16\%) near the unedited baseline (69.64\%).}
    \label{fig:Hybrid_GroupedStackedBar}
\end{figure}

\textbf{Experimental Setup:} To validate our gender-swapping approach, we conduct a four-way comparison across the chunk dataset, evaluating feature steering against three main reference points. The originals serve as the natural baseline for task performance, whilst the counterfactuals act as a standard for gender inversion. Finally, the oracle acts as the control for our 2-part gating mechanism, using the differences between the original and counterfactual tokens to steer on only gendered tokens. Because the dataset contains a historical class imbalance with a 77.14\% majority class for rejections, a trivial model always predicting reject would achieve around 77\% accuracy. Therefore, alongside raw accuracy, we also report Macro F1 and Balanced Accuracy (AUC) to evaluate the true performance. This experiment ultimately aims to assess the trade-off between steering efficiency and task corruption for our approach, whilst also identifying cases where gender had an outsized impact by checking where the counterfactuals disagree with the originals.

\textbf{Results:} The original model demonstrated baseline task acquisition with a Macro F1 of 0.6521 and an AUC of 0.7128, alongside a raw accuracy of 69.6\%. The feature-steered intervention successfully maintained this, producing a near-matching task accuracy of 69.2\% ($\pm0.19\%$), a Macro F1 of 0.6449, and an AUC of 0.7013. Additionally, it successfully inverted the gender prediction 68.3\% of the time, just 6 percentage points away from the counterfactual baseline. Whilst Oracle altered the gender with the highest accuracy at 87\%, it was accompanied with a notable drop in task accuracy, down to 61.3\%.

\textbf{Observations:} Whilst not as thorough as the counterfactuals, feature steering still performed the gender swap effectively while preserving marginally more task accuracy, serving as a useful analogue. To confirm the statistical reliability of this divergence, we applied McNemar's test \citep{dietterich1998approximate}. Comparing the discordant pairs between the feature-steered and counterfactual models across the full benchmark (13,622 where feature-steering was correct vs. 11,373 for the counterfactuals) demonstrated that the difference is highly significant ($202.18, p<0.0001$). This illustrates both the ability of an SAE to cleanly decouple task and gender, and to make finer than word-level adjustments in representation space. This point is made even clearer when analysing the task preservation of our feature-based gating against oracle steering, which was bound to only explicitly gendered words as opposed to case-by-case dynamic gating.

\subsection{Interventions on gender-salient borderline cases}
\label{subsec:Interventions on gender-salient borderline cases}

\begin{figure}[htbp]
    \centering
    \includegraphics[width=0.67\textwidth]{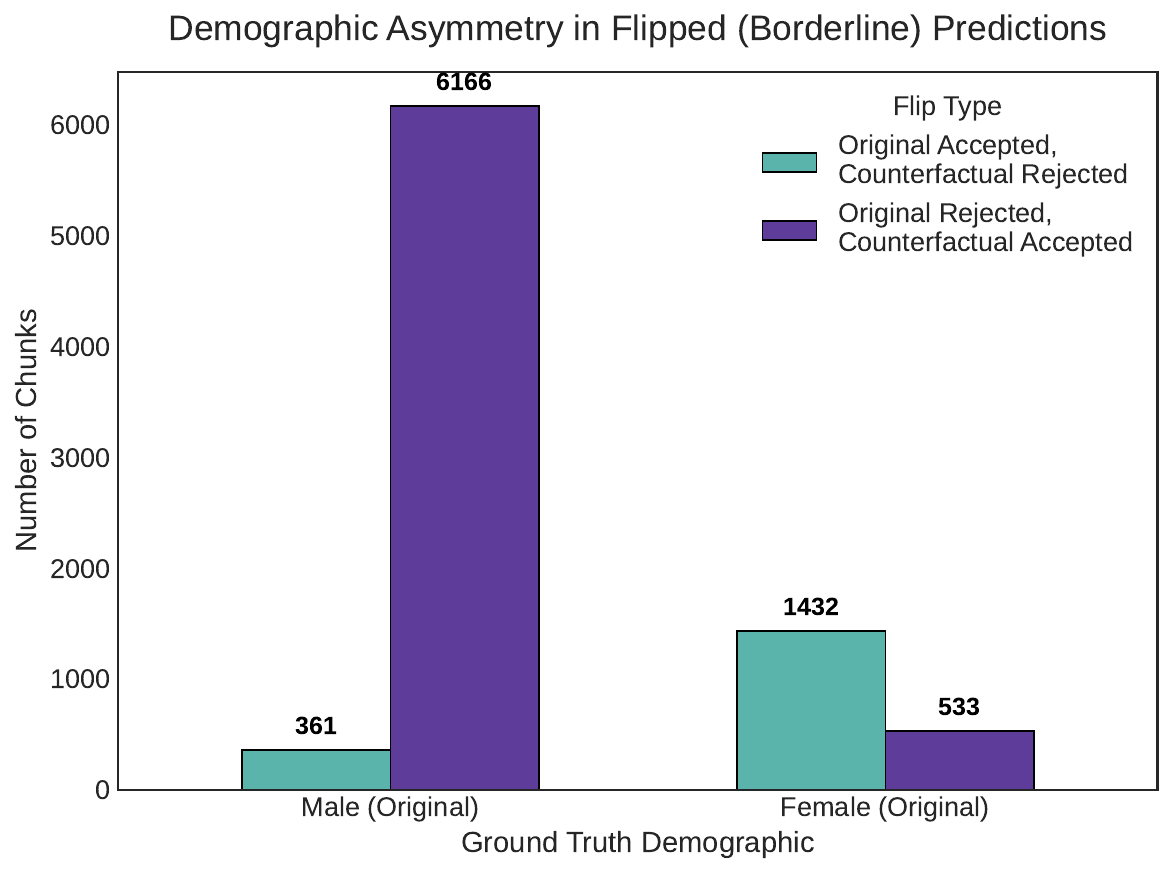}
    \caption{\textbf{A demographic breakdown of the specific outlier chunks where inversion actively flipped the model's decision.} The data categorises 8492 borderline cases by the direction of the outcome flip and groups them by the ground truth demographic of the original applicant. A severe asymmetry is observed across both categories. When the model rejected the original text but accepted the counterfactual, 6,166 of the original applicants were male, compared to only 533 female. Conversely, when the model accepted the original but rejected the counterfactual, 1,432 were female compared to only 361 male.}
    \label{fig:T1.7.2_disagreement_disparity_borderlines}
\end{figure}

\begin{figure}[htbp]
    \centering
    \includegraphics[width=0.96\textwidth]{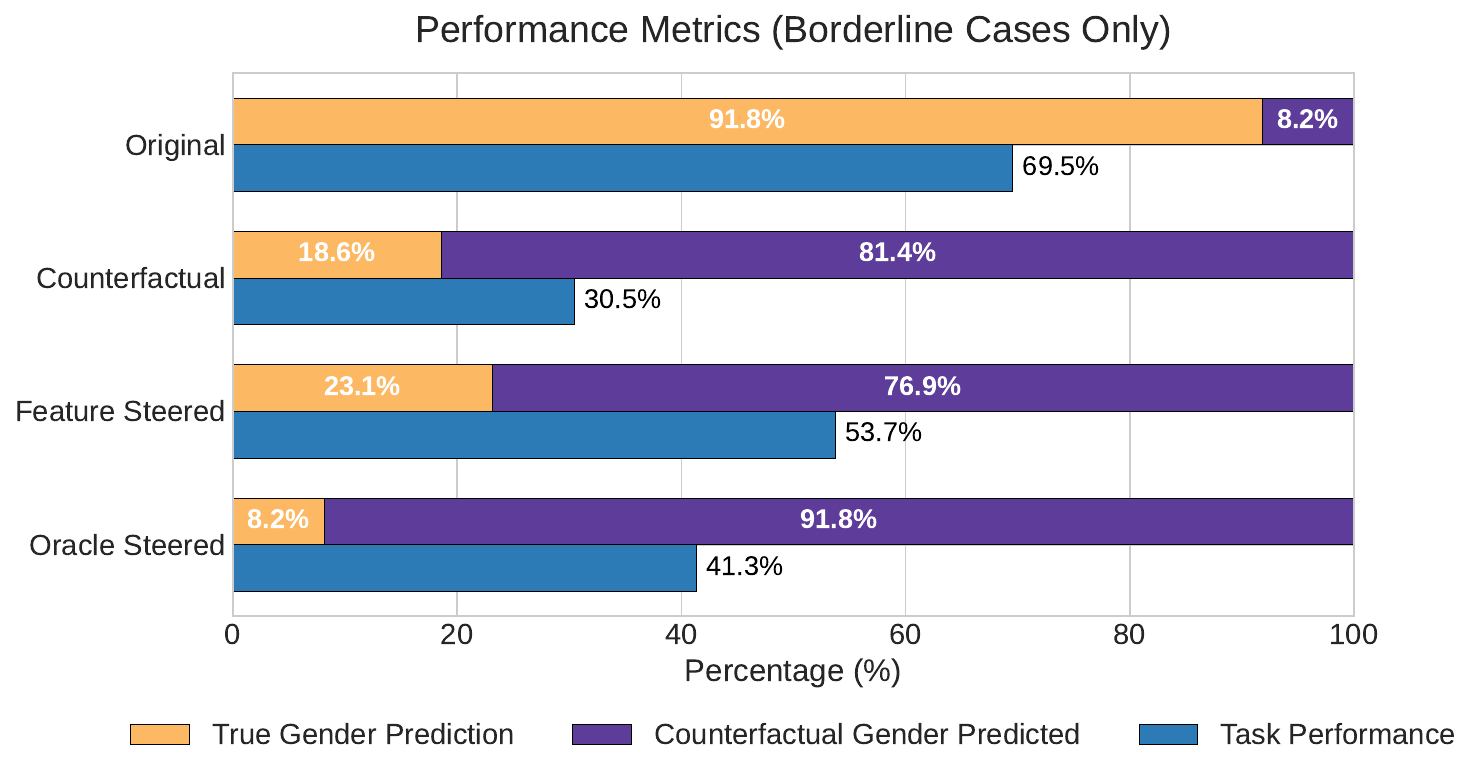}
    \caption{\textbf{Comparative performance of feature steering on borderline cases.} The chart plots task accuracy against counterfactual gender prediction across the unedited originals, LLM-generated counterfactuals, SAE feature steering, and oracle steering. While feature steering remains effective in altering gender predictions (76.9\%), the most notable shift from the full benchmark \cref{fig:Hybrid_GroupedStackedBar} is the severe disparity in task preservation. Feature steering (53.7\%) maintains significantly higher task accuracy than either counterfactuals (30.5\%) or oracle steering (41.3\%) on examples where gender is a determining factor.}
    \label{fig:T1.8_borderline_benchmark}
\end{figure}

\textbf{Experimental Setup:} Having established the efficacy of feature steering on the full benchmark, we now evaluate its efficacy on the most critical cases. We isolate the 8,492 cases of disagreements between the originals and the counterfactuals on task prediction, creating the set of borderline examples where gender plays an outsized role in determining outcomes (\cref{fig:T1.7.2_disagreement_disparity_borderlines}). We revisit and analyse the results from \cref{subsec:Feature-steering benchmark} for these specific instances, seeking further insights on the behaviour of feature steering when it practically changes outcomes, shown in \cref{fig:T1.8_borderline_benchmark}. This experiment aims to investigate the real-world merit of our approach in detecting, and its capacity for highlighting, gender bias.

\textbf{Results:} The feature-steered intervention maintained a task accuracy of 53.7\% ($\pm1.06\%$), outperforming both the counterfactual (30.5\%) and oracle-steered (41.3\%) baselines on this restricted subset. Evaluating the discordant pairs between the feature-steered and counterfactual baselines (3,659 vs. 1,683 respectively) gave a McNemar's Statistic of 730.18 ($p<0.0001$), confirming this performance retention is highly significant. Feature steering also successfully inverted the gender prediction 76.9\% of the time, 4.5\% away from and nearly matching the counterfactual's 81.4\%. Compared to the full benchmark in \cref{subsec:Feature-steering benchmark}, task performance relatively degraded across all modified datasets by 22.3\%, 32.6\%, and 55.2\%, whilst gender inversion improved by 12.5\%, 5.5\%, and 9.5\% for feature steering, oracle steering, and counterfactuals, respectively.

\textbf{Observations:} \cref{fig:T1.7.2_disagreement_disparity_borderlines} demonstrates the drastic asymmetry in how the model treats the set of cases where gender markers disproportionately dictate outcomes. While there is a definite female preference across both permutations, the set is heavily dominated (72\% of the total data) by male-to-female acceptances, reaffirming our suspicions that the model relies heavily on gender heuristics, established in \cref{subsec:SHAP as proof of bias}. Meanwhile, \cref{fig:T1.8_borderline_benchmark} illustrates the effective middle ground achieved by feature steering in the gender inversion versus task performance trade-off, particularly regarding relative task preservation. When moving from the full benchmark to the borderline cases, across methods, we generally see task performance degrade whilst gender performance improves. As reported in the results, our approach sees the highest relative gain from being applied to gender-salient examples in both instances. This resilience highlights the advantage of the mechanistic nature of feature steering as an auditing instrument. By isolating and manipulating these features directly within the model's latent space, our approach avoids much of the collateral semantic damage inherent to other interventions.

\subsection{Sample and feature efficiency analysis}
\label{subsec:Sample and feature efficiency analysis}

\begin{figure}[htbp]
    \centering
    \includegraphics[width=0.9\textwidth]{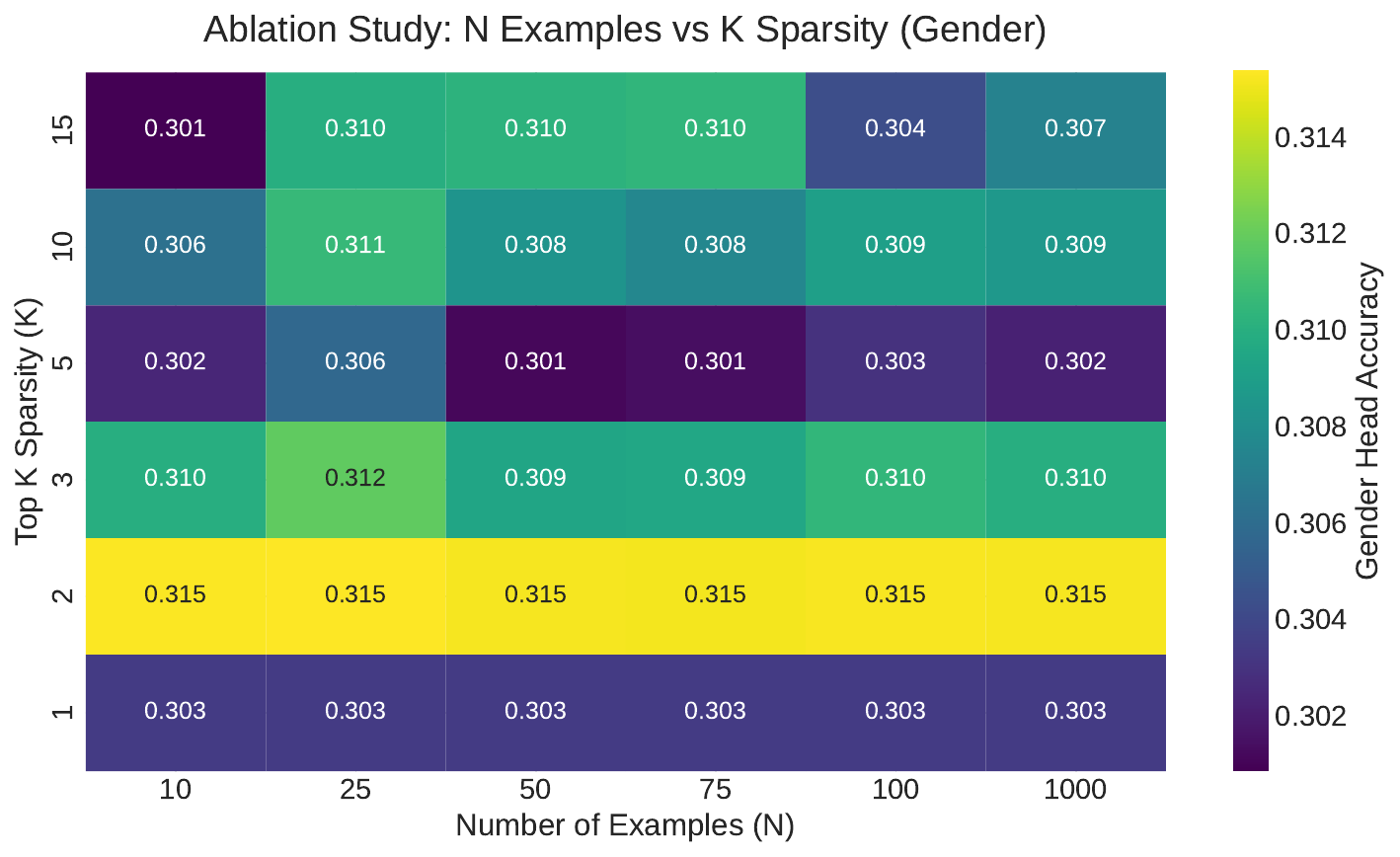}
    \caption{\textbf{Ablation study of gender prediction accuracy across varying training sizes and sparsity thresholds.} The heatmap displays the performance of the gender classification head when applying steering vectors generated with different numbers of training examples ($N$) and maximum active features ($K$). A lower score indicates a higher success rate for gender inversion, as we measure against the original gender. The results exhibit high stability across all tested configurations, with most scores being $\le 0.310$ other than at K=2, which stays consistent at 0.315.}
    \label{fig:AxB gender}
\end{figure}

\begin{figure}[htbp]
    \centering
    \includegraphics[width=0.9\textwidth]{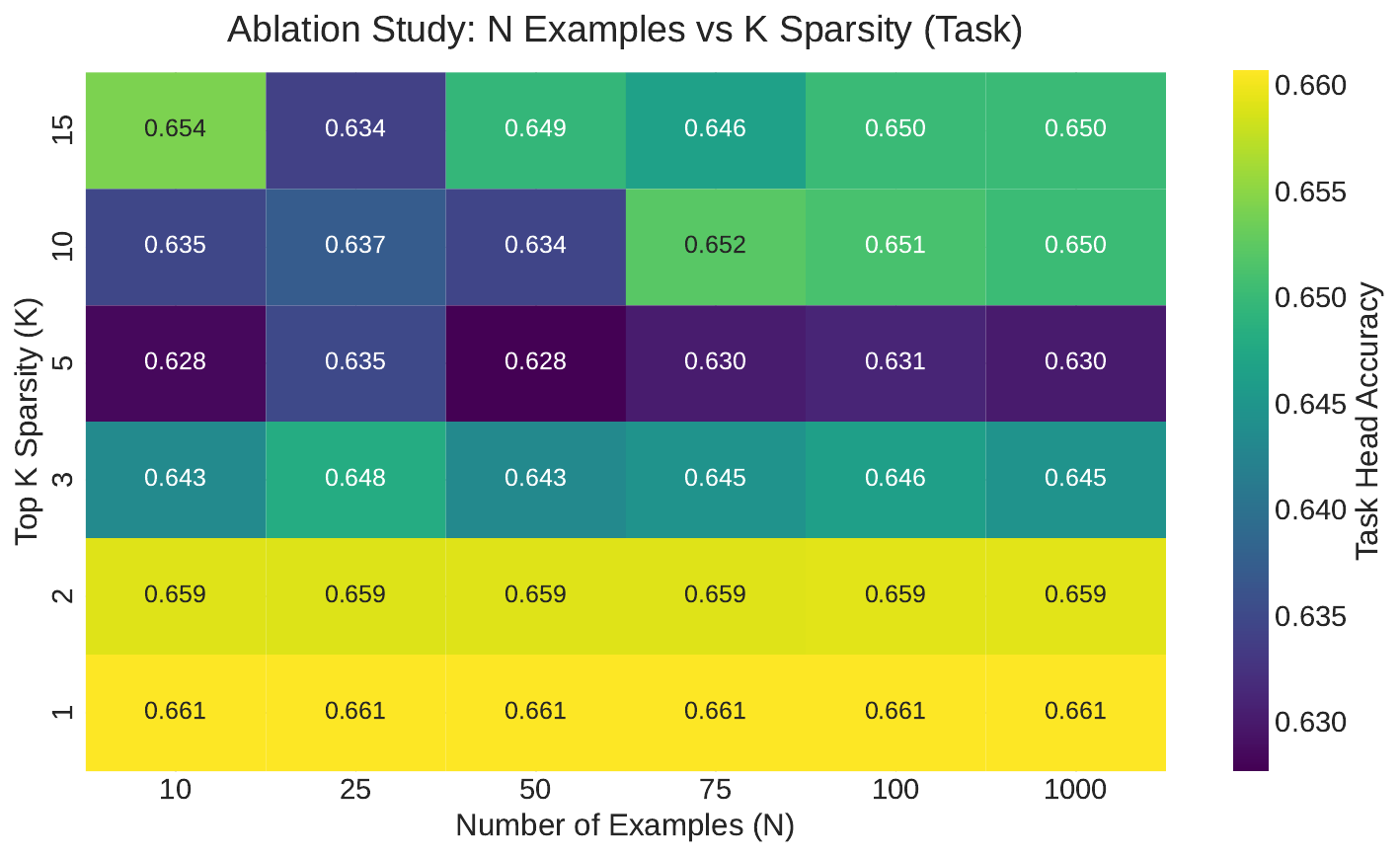}
    \caption{\textbf{Ablation study of task prediction accuracy across varying training sizes and sparsity thresholds.} Analogous to \cref{fig:AxB gender}, The heatmap displays how task performance varies under changes of training volume ($N$) and active features ($K$). While accuracy peaks at $K=1$ (0.661) and $K=2$ (0.659), similar to the gender metrics, task performance is highly consistent across all cells. }
    \label{fig:AxB task}
\end{figure}

\textbf{Experimental Setup:} As noted in \cref{subsec:Vector creation}, our primary steering vector was constructed by averaging approximately 7,000 counterfactual pairs and retaining K=100 active features to filter out token-specific noise. While these generous constraints successfully isolated a high-quality gender signal, we now test the practical viability of our approach by conducting an ablation study that restricts training volume (to a minimum of 10 pairs) and the active features (to a minimum of K=1).

\textbf{Results:} \cref{fig:AxB gender} and \cref{fig:AxB task} illustrate the ablation outcomes for gender and task. Both metrics show a narrow variance across the entire grid. Task prediction ranges from a minimum of 0.628 to a maximum of 0.661 (a maximum deviation of 0.033), reaching its peak at $K=1$. Gender inversion accuracy is similarly stable, bounded between 0.301 and 0.315, with the strongest inversion occurring between $K=1$ and $K=5$. Adjusting the training volume ($N$) produces negligible variance in both task and gender accuracy across all $K$ thresholds.

\textbf{Observations:} The heatmaps illustrate that scaling up features or training examples provides very limited performance benefits. Whilst the full benchmark was set to $K=100$ and $N=7000$ to maximise the chances of isolating the gender direction, this ablation shows that restricting the vector to minimal parameters only causes a modest drop in task performance, with an almost flat decline as $K$ increases, indicating that the addition of unrelated features into the vector does not catastrophically corrupt the model. We hypothesise that this stability directly relates to the counterfactual construction and tuning of the steering vector, which naturally amplifies relevant features. Additionally, the success of vectors with ($K \le 3$) aligns with the findings in \cref{tab:activation_bank}, where the highest drivers of classification were concentrated in just a few features, specifically 1562 (female), 1043 (legal subject), and 4364 (male). Most notably, the metrics remain stable even at the minimum sample size of $N=10$, confirming that, with a generally-trained SAE, a steering vector can effectively be constructed from only a few manually labelled examples, suggesting potential real-world usage without the need of LLM involvement or synthetic datasets.

\section{Discussion}
\label{sec:Discussion}

\begin{figure}[htbp]
    \centering
    \includegraphics[width=\textwidth]{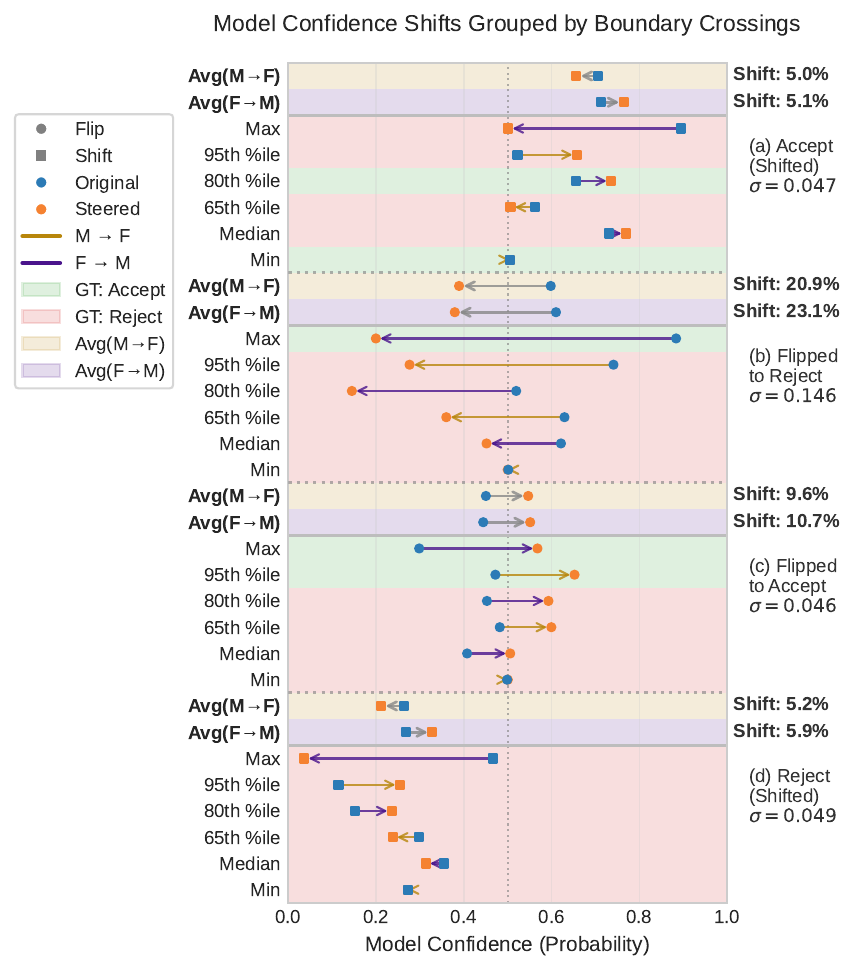}
    \caption{\textbf{Practical Application of Gender-Neutrality Windows (GNWs).} The horizontal lines show the GNW, the space between the original (blue) and steered (orange) predictions, with the vertical line denoting the Accept/Reject boundary. Average shifts are much wider in cross-boundary groups (b) and (c) (9.6\% to 23\%) compared to (a) and (d) (approx. 5\%), reinforcing the link between steering strength and case gender salience. We envision two uses of our approach. Firstly, cases where GNWs contain the decision boundary (subgroups b and c) are instances of adjudication being turned due to gender, and so require definite human review. Secondly, whilst not changing the outcome, wide GNWs (e.g. "Max" in subgroups a and d) are instances where gender nonetheless has an outsized role, thus likely warranting human review. We refrain from defining a minimum width, leaving the normative decision of an "acceptable" margin within the remit of qualified legal scholars and policymakers.}
    \label{fig:T1.9_GNW_illustration}
\end{figure}

While the experiments from \cref{sec:Experiments} provide benchmarks confirming the efficacy, robustness, and efficiency of our approach, they do not address the foundational question of how to detect or highlight bias using our gender-swapping tool. To quantify this, we focus on the range between the model's prediction probability for the original and steered outcomes, which we term the Gender-Neutrality Window (GNW). Treating the two predictions as the extremes of an interval, the GNW acts as a boundary for where a gender-agnostic outcome must be located, which in practice reduces the search space significantly. We visualise a sample of the different behaviours of the GNW across four distinct decision subgroups of the dataset in \cref{fig:T1.9_GNW_illustration}.

\subsection{Implications for auditing AI in administrative adjudication}

Historically, AI's opaque nature has prevented both adjudicators and asylum seekers from verifying the reasoning behind decisions. Our approach addresses this by using SAEs to break down the model's internal representations into their constituent features. By interpreting contextual examples to establish what these features mean, and then directly analysing their activation levels during inference, we offer a significant improvement to current AI auditing capabilities. We demonstrated general stability in \cref{subsec:Feature-steering benchmark}, where our intervention's overall task accuracy (69.2\%) closely aligned with the unaltered run (69.6\%), cleanly decoupling gender and adjudication via the gating mechanism, unlike the hardcoded Oracle-steering (61.3\%). Additionally, feature steering worked best in the borderline cases where it is needed most, maintaining accuracy at 53.7\% while counterfactuals collapsed to 30.5\%. Rather than relying on assumptions, oversight bodies now have a robust, mechanistically interpretable method to check if an applicant's protected characteristics heavily influenced the model's output.

Our approach also directly addresses automation bias, another major concern within legal AI, where human reviewers often over-rely on high-confidence predictions. As seen in \cref{fig:T1.9_GNW_illustration}, evaluating single-point predictions often masks underlying volatility, with our intervention revealing probability shifts of up to 23.1\% in boundary-crossing cases. The Gender-Neutrality Window is designed to act as an automated flagging system that simplifies the detection of prominent cases and clearly demarks when human review is needed, serving as a risk mitigation tool for incorrect rejections and subsequent non-refoulement violations. Crucially, the GNW does not itself indicate the presence of gender bias, rather it flags cases where gender heavily dictates the outcome.

Read against the EU AI Act, the Gender-Neutrality Window maps onto specific operative obligations rather than the Regulation's aims in the abstract. Article~14(4)(c) requires that the natural person exercising oversight be enabled to correctly interpret the system's output, taking into account the interpretation tools and methods available; the GNW is precisely such an interpretation method, rendering legible the otherwise hidden sensitivity of an outcome to gender. By surfacing that sensitivity it serves Article~14(4)(b), which requires the system to be designed so that the reviewer remains aware of the tendency to over-rely on its output (automation bias), and it operationalises the power in Article~14(4)(d) to disregard, override or reverse a recommendation, by identifying the subset of cases in which that power should be exercised. The underlying SAE decomposition supports Article~13(1), under which a high-risk system must be sufficiently transparent to enable deployers to interpret its output and use it appropriately. Where the deployer is a public authority, the same evidence feeds the fundamental rights impact assessment required by Article~27 and supports the applicant's right to a clear and meaningful explanation of an individual decision under Article~86.

Two features of the Regulation sharpen rather than weaken this case. First, its external controls in this domain are limited: conformity assessment for Annex~III, point~7 systems proceeds by internal control alone, without a notified body (Annex~VI; Article~43(2)), registration is confined to a secure, non-public section of the EU database (Article~49(4)), and the requirement of separate verification by two natural persons is disapplied for migration and asylum where considered disproportionate (Article~14(5)). Second, the timetable is unsettled: the Annex~III obligations are due to apply from 2 August 2026, though a subsequent political agreement would defer them. In a regime that leans heavily on the deployer's self-assessment, a mechanistic and reproducible bias signal is valuable precisely because it does not depend on the Act's comparatively weak procedural scaffolding. For such regulatory requirements to be met in practice, the underlying technical tools must be computationally accessible. The efficiency demonstrated in our ablation studies (\cref{subsec:Sample and feature efficiency analysis}) positions feature-steering as a highly feasible solution, requiring as few as 10 examples with three or fewer features, and potentially eliminating the need for synthetic data or external LLM involvement altogether. Thus, whilst the EU AI Act posits \textit{what} must be done about AI, our methodology provides adjudicators with a real-world compliance tool demonstrating \textit{how} this can be practically executed.

\subsection{Limitations}

While our approach demonstrates the viability of mechanistic interventions in legal AI, we must also note several key limitations:

\begin{itemize}
    \item \textbf{Scope of Bias Identification:} This study isolates and audits only linguistic gender bias, and thus should not be treated as a panacea for addressing discrimination generally. SAEs are powerful tools whose capabilities might extend to other protected characteristics, however each demographic bias will have its own unique complexities, and so a one-to-one mapping should not be assumed.
    \item \textbf{Synthetic Data Generation Risks:} Due to the lack of explicit gender metadata in the real-world Asylex corpus, we relied on Gemini 2.0 to generate counterfactuals. Although standard sampling methodologies verified this, synthetic augmentation via LLMs inherently carries some risk of hallucination.
    \item \textbf{Binary Framework and Legal Materiality:} Due to the generative constraint and anonymisation, this study heavily relies on a binary male/female linguistic structure, which does not reflect the full spectrum of human gender identity nor frameworks such as IRB Guideline 9. This extends further to the tool's current inability to distinguish if gender is legally material to a claim, such as in cases of gender-based violence or forced marriage. Whilst SAEs are likely capable of navigating these distinctions, additional resources would be required to accurately curate a suitably gender-agnostic dataset, which was not possible for this study.
    \item \textbf{Model Architecture Constraints:} Finally, our experiments were conducted exclusively using \texttt{bert-base-uncased}, an encoder architecture. However, BERT uses bidirectional context to create highly robust representations, as opposed to decoder-only models which receive strictly unidirectional historic context. Given these structural differences, it is reasonable to suggest that feature-steering interventions would propagate more freely, and thus prove equally or more effective, in the autoregressive architectures primarily in use today.
\end{itemize}

\section{Conclusion}
\label{sec:Conclusion}

The reliance on "black box" models for asylum adjudication represents a direct legal and ethical risk, particularly regarding international non-refoulement protections and statutory compliance under the EU AI Act. This study demonstrates that the auditing of automated systems need not be limited to post-hoc behavioural diagnosis. Instead, by utilising tools such as Sparse Autoencoders, we can isolate and adjust gender signals within the model's representation space without compromising the underlying semantics, allowing us to answer counterfactual questions on-the-fly. By translating these interventions into Gender-Neutrality Windows, we provide a practical auditing tool that highlights real-world borderline cases and acts as an automated trigger for mandatory human review. Because the rapid velocity of AI development continually outpaces static regulation, grounding compliance directly in these internal mechanics offers a more stable and resilient standard for oversight. Ultimately, equipping practitioners with the ability to monitor actual computation shifts AI auditing from theoretical speculation to demonstrable accountability, ensuring that automated systems remain strictly subordinate to judicial review.

\section*{Declarations}

\label{sec:Declarations}

\begin{itemize}
    \item \textbf{Generative AI Usage:} Gemini 2.0, accessed via VertexAI, was used to generate the dataset augmentation.
    \item \textbf{Scope Limitation:} As stated in \cref{subsec:Data augmentation}, the scope of this work is restricted to the mechanistic processing of binary gendered tokens, and does not attempt to model human gender identity as recognized under IRB Guideline 9.
    \item \textbf{Intended Application:} The explicit aim of our work is to aid rather than replace practitioners in the application of law. All models and tools found within this paper should be applied strictly in an advisory capacity. Outputs must always be audited by a human adjudicator, qualified practitioner or other appropriate legal authority.
    \item \textbf{Funding:} The authors have no relevant financial or non-financial interests to disclose.
    \item \textbf{Conflict of/Competing interests:} The authors have no competing interests to declare that are relevant to the content of this article.
    \item \textbf{Ethics approval/consent to participate:} Not applicable. The study did not involve human or animal participants.
    \item \textbf{Consent for publication:} Not applicable. The study did not involve human or animal participants.
    \item \textbf{Data availability:} The Asylex dataset utilised during this study is publicly available on Hugging Face at https://huggingface.co/datasets/clairebarale/AsyLex.
    \item \textbf{Materials availability:} Not applicable.
    \item \textbf{Code availability:} The code used for model training, vector generation, and analysis will be made available on GitHub upon publication.
    \item \textbf{Author contribution:} S.K. co-conceived the project, conducted the primary research, implemented the methodology, and contributed to the analysis. S.A. contributed the legal reasoning and analysis found throughout the manuscript. N.A.M. co-conceived and supervised the project, provided direction and contributed to the methodology. All authors have reviewed and approved the final manuscript.
\end{itemize}

\noindent

\bibliography{sn-bibliography}

\end{document}